\documentclass{article}

\usepackage[preprint]{cpal_2027}

\usepackage{algorithm}
\usepackage{algorithmic}
\usepackage{graphicx}
\usepackage{subfig}
\usepackage{makecell}
\usepackage{booktabs}
\usepackage{multirow}
\usepackage{adjustbox}
\usepackage[table]{xcolor}
\usepackage[bookmarks=false]{hyperref}
\usepackage{url}
\usepackage{mathtools}
\usepackage{enumitem}
\usepackage{amssymb}
\usepackage{caption}
\usepackage{float}

\title{Discriminative Flow Matching: A Teacher-Guided Feature Regularizer}

\author{%
  \textbf{Om Govind Jha}$^{1}$ \qquad
  \textbf{Manoj Bamniya}$^{2}$ \qquad
  \textbf{Ayon Borthakur}$^{2}$ \\
  {\small $^{1}$Indian Institute of Science, Bengaluru \qquad $^{2}$Indian Institute of Technology Guwahati, India} \\
  {\footnotesize\texttt{omgovindjha@iisc.ac.in} \quad \texttt{manojbamniya832@gmail.com} \quad \texttt{ayon.borthakur@iitg.ac.in}}
}
\begin{document}

\maketitle

\begin{abstract}
We investigate whether a teacher-guided latent vector field can serve as a feature-space regularizer for discriminative visual representation learning. We introduce Discriminative Flow Matching (DFM), a framework in which a strongly augmented student representation is paired with a weakly augmented representation from an exponential-moving-average (EMA) teacher. A conditional vector field is trained along linear interpolations between the two representations, while a sample-dependent scalar gate scales the predicted residual and an endpoint constraint couples the refined representation to the teacher target. The EMA teacher is used only during training, and on standard CIFAR-100 classification the remaining auxiliary modules can be discarded at inference with minimal accuracy change (our compression, retrieval, and CIFAR-100 pruning evaluations retain the one-step refined feature). Across evaluations on CIFAR-100, CUB-200, FGVC-Aircraft, and Stanford Cars and in ViT-Base scaling, DFM improves over the baseline on most benchmarks, lowers expected calibration error (ECE) on pretrained fine-grained benchmarks, and degrades more gently than Mixup-CutMix, label smoothing, and the baseline under zero-shot structured MLP-channel pruning on CUB-200, FGVC-Aircraft, and CIFAR-100. Furthermore, after recovery fine-tuning under quantization and structured pruning without re-indexing existing database embeddings, DFM achieves $55.67 \pm 0.70\%$ mean un-reindexed top-1 retrieval accuracy ($67.00 \pm 0.79\%$ with 4-bit weights and 8-bit activations) across a 50/50 mixed database, preserving higher mean-centered cosine alignment ($0.82$) and lower cross-model bias ($34.54 \pm 0.80\%$) than standard regularizers. Finally, training DFM and Mixup-CutMix separately and averaging their predicted probabilities avoids the interference seen under joint training, outperforming both standalone models and joint training on all three tested benchmarks.
\end{abstract}

\section{Introduction}

\looseness=-1 Deep neural classifiers often rely on data augmentation and regularization to improve generalization. A large body of work modifies the training examples or their labels, including Mixup \citep{Zhang2017mixupBE}, CutMix \citep{yun2019cutmix}, and AugMix \citep{hendrycks2020augmix}, alongside label smoothing. These approaches primarily intervene in the input or label space, while a separate line of work directly constrains the learned representation across different views of the same example \citep{caron2021dino}.
\looseness=-1 Teacher-student methods provide one such mechanism by constructing stable representation targets. Mean Teacher uses an exponential moving average (EMA) of the student parameters to obtain temporally smoothed targets \citep{Tarvainen2017MeanTA}, while BYOL \citep{Grill2020BootstrapYO} and DINO \citep{caron2021dino} demonstrate the effectiveness of slowly updated target networks for learning visual representations. More broadly, methods such as SimCLR \citep{pmlr-v119-chen20j}, SimSiam \citep{Chen_2021_CVPR}, Barlow Twins \citep{pmlr-v139-zbontar21a}, and VICReg \citep{bardes2022vicregvarianceinvariancecovarianceregularizationselfsupervised} show that explicitly shaping relationships between representations can provide an effective form of regularization. While these approaches typically align or constrain representations directly at their endpoints or via feature statistics, they do not supervise a conditional vector field along intermediate linear interpolations between paired views.

\looseness=-1 We therefore study a feature-space regularization strategy in which a strongly augmented student representation is paired with a weakly augmented EMA-teacher representation of the same example. Rather than relying solely on direct target matching, we regularize along the linear interpolation between the paired representations using a conditional vector field, a sample-dependent scalar gate, and an endpoint constraint. Because the field is conditioned on the source representation, the paired endpoint and displacement remain algebraically recoverable from the conditioning variables, so we treat DFM as a training-time feature regularizer evaluated empirically against direct matching and ablations rather than as an unrecoverable transport map. Flow Matching (FM) \citep{Lipman2022FlowMF} was originally developed as a simulation-free objective for generative transport, and has since been extended to tasks including segmentation \citep{caetano2026symmflow} and latent representation learning \citep{chi2026disentangledrepresentationlearningflow}. Our use of Flow Matching is more local and discriminative: the field is learned between two representations of the same example rather than between a noise distribution and a data distribution.

\looseness=-1 To this end, we introduce DFM. At inference, we evaluate the field once at the student representation and apply a single residual update, without multi-step ODE integration \citep{DBLP:journals/corr/abs-1806-07366}. Evaluating the training and inference roles separately shows that most of the observed gain is already present in the trained representation.

Our main contributions are as follows:
\begin{itemize}[leftmargin=*]
    \item We introduce DFM, a teacher-guided flow-matching objective as a training-time feature-space regularizer between strongly augmented student and weak-view EMA-teacher representations, allowing training-only deployment on standard CIFAR-100 classification while evaluating the optional one-step refined feature in compression, retrieval, and CIFAR-100 pruning benchmarks.

    \item We evaluate DFM's components (gate, source conditioning, endpoint loss, and flow weight) by ablation, and separate training-time representation learning from one-step inference refinement, showing that most of the gain is already absorbed into the unrefined backbone.

    \item We benchmark DFM across classification, calibration, zero-shot structured MLP-channel pruning, and five-seed zero-backfill mixed-database retrieval under both quantization and pruning after recovery fine-tuning, showing that DFM preserves mean-centered feature alignment and reduces the cross-model drift bias that degrades standard regularizers.

    \item We evaluate post-training probability averaging of separately trained regularizers, contrasting it against joint multi-regularizer training and showing where DFM provides complementary partner gains.
\end{itemize}

\section{Related Work}

\textbf{Input- and label-space regularization.}
Mixup trains on convex combinations of samples and labels \citep{Zhang2017mixupBE}, while CutMix replaces image regions with content from another sample \citep{yun2019cutmix}. AugMix constructs multiple augmented chains and mixes them to improve robustness to corruption \citep{hendrycks2020augmix}, and label smoothing softens target distributions.

\textbf{Latent representation learning.}
\looseness=-1 While input augmentations operate on pixels, representation learning directly shapes the latent geometry. Contrastive methods pull augmented views of the same image together while repelling different images \citep{pmlr-v119-chen20j}, a principle extended to supervised settings using class labels \citep{NEURIPS2020_d89a66c7}. To avoid representation collapse without negative samples, Siamese architectures employ stop-gradient operations and asymmetric predictors \citep{Grill2020BootstrapYO, Chen_2021_CVPR, caron2021dino}, or enforce redundancy reduction across feature dimensions \citep{pmlr-v139-zbontar21a, bardes2022vicregvarianceinvariancecovarianceregularizationselfsupervised}. Other approaches directly constrain latent space by minimizing intra-class feature variance \citep{wen2016eccv-discriminative}.

\textbf{Teacher-student representations.}
\looseness=-1 EMA teachers provide temporally smoothed targets in consistency-based semi-supervised learning \citep{Tarvainen2017MeanTA}. The broader paradigm of knowledge distillation often utilizes teacher networks to guide student logits \citep{Hinton2015DistillingTK} or intermediate structural features \citep{romero2015fitnetshintsdeepnets, Park_2019_CVPR}, sometimes trained simultaneously in a mutual learning setup \citep{Zhang_2018_CVPR}. We use the EMA mechanism as a stable, sample-specific target and learn a conditional vector field for the student-to-teacher displacement rather than enforcing feature equality alone.

\textbf{Flow Matching and latent transport.}
\looseness=-1 Flow Matching learns vector fields by regressing velocities along prescribed probability paths \citep{Lipman2022FlowMF}. Recent work has applied flow matching to semantic generation and classification \citep{caetano2026symmflow}, to disentangled representation learning \citep{chi2026disentangledrepresentationlearningflow}, and to multimodal latent distributions \citep{Luo_2026_CVPR}. Our formulation differs in its target and role: a teacher-conditioned latent field models the per-example displacement from a strongly augmented student representation toward a weak-view EMA-teacher representation, with a scalar gate and an endpoint constraint. Calibration \citep{pmlr-v70-guo17a}, structured pruning, post-quantization recovery, and post-training probability averaging characterize deployment trade-offs.

\section{Problem Formulation}
\label{sec:prob}

We consider a standard supervised classification setup in which $(x,y)$ denotes a labeled sample, with $y\in\{1,\ldots,C\}$. To induce a meaningful representation discrepancy, we construct two distinct views of the same image: a weakly augmented view $x^{w}$ and a strongly augmented view $x^{s}$.

The active student backbone $f_{\theta}$ processes the strong view to produce the initial representation:
\begin{equation}
    z_s=f_{\theta}(x^{s})\in\mathbb{R}^{d}.
\end{equation}
Simultaneously, an exponential-moving-average (EMA) copy of the backbone, $f_{\bar{\theta}}$, processes the weak view to generate the stable target representation:
\begin{equation}
    z_t=f_{\bar{\theta}}(x^{w})\in\mathbb{R}^{d}.
\end{equation}
To maintain the teacher's stability, gradients are not propagated through $f_{\bar{\theta}}$. Instead, the teacher parameters are smoothly updated after each optimization step according to:
\begin{equation}
    \bar{\theta}\leftarrow
    \gamma\bar{\theta}+(1-\gamma)\theta,
\end{equation}
\looseness=-1 using a decay rate of $\gamma=0.999$ throughout our main CIFAR/transfer experiments (and $\gamma=0.995$ in the fine-grained runs detailed in Appendix~\ref{sec:avg}). The teacher representation is treated as stop-gradient: no gradient is propagated through the EMA teacher, and the flow-matching displacement is a fixed regression target for each forward pass. The flow-matching loss therefore does not update the teacher through the target representation.

Importantly, under this formulation, the teacher is not a generic class prototype; it is a sample-specific, temporally smoothed representation of the exact same underlying image. While we later introduce class-centroid analyses to measure the resulting geometry, these centroids are never used as targets during training.

\section{Methodology}

\looseness=-1 Starting from the paired student representation $z_s = f_\theta(x^s)$ and stop-gradient teacher representation $z_t = f_{\bar{\theta}}(x^w)$ defined in Section~\ref{sec:prob}, DFM regularizes $z_s$ in four connected stages: (i) defining a clipped linear interpolation path from $z_s$ to $z_t$ (Section~\ref{sec:path}), (ii) predicting a sample-gated velocity field along that path (Section~\ref{sec:gate_fm}), (iii) forming a one-step refined representation $\hat{z}$ at $\tau=0$ (Section~\ref{sec:refine}), and (iv) jointly supervising $z_s$, $\hat{z}$, and the gated velocity field before optionally discarding the auxiliary flow modules at inference (Sections~\ref{sec:obj}--\ref{sec:opt_arch}).

\subsection{Conditional interpolation path}
\label{sec:path}

For each training example, we connect the strongly augmented student representation $z_s$ to the weak-view EMA-teacher representation $z_t$ via a straight latent trajectory:
\begin{equation}
    z(\tau) = (1-\tau)z_s + \tau z_t,
    \qquad \tau \sim \mathcal{U}(0,1).
\end{equation}
Traversing this path from $\tau=0$ ($z_s$) to $\tau=1$ ($z_t$) requires the constant displacement velocity
\begin{equation}
    u^\star = z_t - z_s.
\end{equation}
Because student--teacher pairs regularly exhibit displacement norms above $5$ during training, we bound the regression target to a maximum $\ell_2$ norm of $5$ with $\epsilon = 10^{-6}$ (sensitivity to this threshold is reported in Appendix~\ref{app:clip}):
\begin{equation}
    \tilde{u}
    =
    u^\star
    \min\!\left(1,\frac{5}{\|u^\star\|_2+\epsilon}\right).
\end{equation}

To predict this displacement along the path, we parameterize a conditional vector field
\begin{equation}
    v_{\psi}\big(z(\tau) + e(\tau), z_s\big) \in \mathbb{R}^{d},
\end{equation}
\looseness=-1 which adds a learned time embedding $e(\tau)$ indicating position along the trajectory to the interpolated state $z(\tau)$ and concatenates it with the source student state $z_s$. Because $z_s$ is provided as conditioning alongside $z(\tau)$, the paired target endpoint and displacement remain algebraically recoverable from the inputs; accordingly, we treat DFM as a structured feature-space regularizer along the student--teacher path rather than an unrecoverable transport map.

\subsection{Sample-dependent residual gate and flow-matching loss}
\label{sec:gate_fm}

Because the discrepancy between $z_s$ and $z_t$ varies across samples depending on augmentation severity and feature confidence, we modulate the predicted velocity with a sample-dependent scalar gate computed from the source representation $z_s$:
\begin{equation}
    a_\phi(z_s) = W_2\,\mathrm{ReLU}(W_1 z_s + b_1) + b_2,
    \qquad
    \alpha_{\phi}(z_s) = \sigma\!\left(a_{\phi}(z_s)\right) \in (0,1),
\end{equation}
where $W_1 \in \mathbb{R}^{(d/4)\times d}$ and $W_2 \in \mathbb{R}^{1\times (d/4)}$. Scaling the vector field by $\alpha_\phi(z_s)$ yields the effective gated velocity
\begin{equation}
    \tilde{v}_{\psi,\phi}\big(z(\tau), z_s, \tau\big)
    =
    \alpha_{\phi}(z_s)\,v_{\psi}\big(z(\tau) + e(\tau), z_s\big),
\end{equation}
which is trained to match the clipped target displacement $\tilde{u}$ via the mean-squared-error flow-matching loss
\begin{equation}
    \mathcal{L}_{\mathrm{FM}}
    =
    \mathbb{E}_{\tau \sim \mathcal{U}(0,1)}
    \left[
    \frac{1}{d}
    \left\|
    \alpha_{\phi}(z_s)\,v_{\psi}\big(z(\tau) + e(\tau), z_s\big)
    -
    \tilde{u}
    \right\|_2^2
    \right].
\end{equation}
Note that because $\mathcal{L}_{\mathrm{FM}}$ supervises only the product $\alpha_\phi(z_s)v_\psi(\cdot)$, the scalar gate and vector field magnitude are coupled rather than separately identifiable.

\subsection{One-step latent refinement}
\label{sec:refine}

\looseness=-1 Whereas $\mathcal{L}_{\mathrm{FM}}$ trains $\tilde{v}_{\psi,\phi}$ at random interior points $\tau \in (0,1)$, obtaining a corrected feature representation from $z_s$ requires evaluating the learned velocity at the trajectory start $\tau=0$ (where $z(0)=z_s$). Rather than numerically integrating a multi-step ODE, we apply a single Euler step from $\tau=0$:
\begin{equation}
    \hat{z}
    =
    z_s + \alpha_{\phi}(z_s)\,v_{\psi}\big(z_s + e(0), z_s\big).
    \label{eq:refine}
\end{equation}
This one-step update serves two distinct roles:
\begin{enumerate}[leftmargin=*,nosep]
    \item \textbf{Training-time supervision:} During every training step, $\hat{z}$ is passed to the classifier head and endpoint loss (Section~\ref{sec:obj}) so that moving $z_s$ along the learned field directly improves class separability and teacher alignment.
    \item \textbf{Optional inference-time refinement:} At test time, we can either classify $z_s$ directly with the backbone alone (discarding $v_\psi$ and $\alpha_\phi$ completely) or apply Eq.~\eqref{eq:refine} once before the linear head $\hat{y} = \arg\max_c h_c(\hat{z})$. Separating the two in Section~\ref{sec:results} shows that almost all of DFM's gain is already absorbed into the trained backbone $f_\theta$.
\end{enumerate}

\subsection{Joint training objective}
\label{sec:obj}

To couple representation learning with discriminative supervision, we apply the linear classification head $h(\cdot)$ to both the unrefined student representation $z_s$ and the one-step refined representation $\hat{z}$:
\begin{equation}
    \mathcal{L}_{\mathrm{CE}}^{s} = \mathrm{CE}\!\left(h(z_s), y\right),
    \qquad
    \mathcal{L}_{\mathrm{CE}}^{r} = \mathrm{CE}\!\left(h(\hat{z}), y\right).
\end{equation}
In addition, an endpoint consistency loss anchors the one-step refined feature $\hat{z}$ directly to the stop-gradient teacher target $z_t$ via feature-wise mean squared error:
\begin{equation}
    \mathcal{L}_{\mathrm{Trans}}
    =
    \frac{1}{d}
    \left\|
    \hat{z} - \mathrm{sg}(z_t)
    \right\|_2^2.
\end{equation}
Combining all four terms yields the end-to-end training objective:
\begin{equation}
\boxed{
\mathcal{L}
=
0.3\,\mathcal{L}_{\mathrm{CE}}^{s}
+
\mathcal{L}_{\mathrm{CE}}^{r}
+
\lambda_{\mathrm{FM}}\mathcal{L}_{\mathrm{FM}}
+
\beta_{\mathrm{Trans}}\mathcal{L}_{\mathrm{Trans}}
}
\label{eq:total}
\end{equation}
Throughout the experiments, we fix $\lambda_{\mathrm{FM}} = 0.25$ and $\beta_{\mathrm{Trans}} = 0.25$ (sensitivity to $\lambda_{\mathrm{FM}}$ is evaluated in Appendix~\ref{app:clip}).

\subsection{Architecture, training-time overhead, and optimization}
\label{sec:opt_arch}

\looseness=-1 The student backbone $f_\theta$, classification head $h$, vector field $v_\psi$, time embedding $e(\tau)$, and scalar gate $\alpha_\phi$ are optimized jointly end-to-end (Algorithm~\ref{alg:dfm}), while the EMA teacher $f_{\bar{\theta}}$ is updated solely via exponential moving averaging after each step. On from-scratch CIFAR-100, $f_\theta$ is a 6-layer Vision Transformer \citep{Dosovitskiy2020AnII} with embedding dimension $d=192$, $6$ attention heads, patch size $4$, and MLP expansion ratio $2.0$ (with pretrained ViT-Tiny and ViT-Base configurations for transfer and fine-grained benchmarks detailed in Section~\ref{sec:setup} and Appendix~\ref{sec:avg}).

\looseness=-1 For the auxiliary modules, the time-conditioned interpolated state and source feature $z_s$ are concatenated into a $2d$-dimensional vector and passed through $v_\psi$, which consists of a linear projection ($2d \rightarrow 2d$), LayerNorm, ReLU activation, dropout ($p=0.1$), and a linear output layer ($2d \rightarrow d$). The scalar gate $\alpha_\phi$ is a lightweight two-layer MLP ($d \rightarrow d/4 \rightarrow 1$) with ReLU and sigmoid activations. Crucially, the EMA teacher $f_{\bar{\theta}}$ is used exclusively during training; when classifying the backbone representation $z_s$ directly at test time, the auxiliary flow modules ($v_\psi$, $e(\tau)$, and $\alpha_\phi$) can likewise be discarded for zero additional parameters or inference FLOPs over the standard baseline. In our CIFAR-100 pruning and five-seed mixed-database retrieval evaluations, we extract the one-step refined feature $\hat{z}$ (and corresponding logits).

\looseness=-1 Across from-scratch CIFAR-100 runs, all trainable parameters are optimized for $300$ epochs using AdamW with batch size $512$, initial learning rate $5\times 10^{-4}$ with a 5-epoch linear warmup and cosine decay, weight decay $10^{-4}$, and gradient-norm clipping at $1.0$. Pretrained transfer and fine-grained training schedules follow the hyperparameters in Appendix~\ref{sec:avg}.
Multi-chain AugMix incurs noticeably higher training-time overhead than DFM.

\begin{algorithm}[tb]
\footnotesize
\caption{Teacher-guided flow refinement training}
\label{alg:dfm}
\begin{algorithmic}[1]
\REQUIRE student parameters $\theta$, EMA parameters $\bar{\theta}$, batch $(x,y)$
\STATE Sample weak and strong views $x^w, x^s$
\STATE $z_s \leftarrow f_\theta(x^s)$; $z_t \leftarrow f_{\bar{\theta}}(x^w)$
\STATE Sample $\tau \sim \mathcal{U}(0,1)$ and compute $z(\tau) = (1-\tau)z_s + \tau z_t$
\STATE Compute clipped target displacement $\tilde{u}$
\STATE Compute $\alpha_\phi(z_s)$ and $v_\psi(z(\tau)+e(\tau),z_s)$ for $\mathcal{L}_{\mathrm{FM}}$
\STATE Separately evaluate $v_\psi(z_s+e(0),z_s)$ and compute $\hat{z} = z_s + \alpha_\phi(z_s)v_\psi(z_s+e(0),z_s)$
\STATE Compute $\mathcal{L}_{\mathrm{CE}}^s$, $\mathcal{L}_{\mathrm{CE}}^r$, $\mathcal{L}_{\mathrm{FM}}$, and $\mathcal{L}_{\mathrm{Trans}}$
\STATE Minimize Eq.~\eqref{eq:total}
\STATE Update $\theta$ with AdamW and $\bar{\theta} \leftarrow \gamma\bar{\theta} + (1-\gamma)\theta$
\end{algorithmic}
\end{algorithm}

\section{Experimental Setup}
\label{sec:setup}

\textbf{Datasets and augmentations.}
\looseness=-1 We evaluate five datasets: \textbf{CIFAR-100} \citep{Krizhevsky2009CIFAR} ($32\times32$, 100 classes, trained from scratch and in pretrained transfer), \textbf{Tiny-ImageNet} \citep{Le2015TinyIV} ($64\times64$, 200 classes, pretrained transfer), and fine-grained benchmarks \textbf{CUB-200} \citep{Wah2011CUB} (200 bird species), \textbf{FGVC-Aircraft} \citep{Maji2013Aircraft} (100 aircraft variants), and \textbf{Stanford Cars} \citep{Krause2013Cars} (196 car models) using pretrained backbones. During training, the teacher sees a weak view with only random crops and horizontal flips, and the student sees a strong view that adds CIFAR AutoAugment \citep{DBLP:conf/cvpr/CubukZMVL19} and random erasing (probability $0.25$). Evaluation uses unaugmented, normalized test images. Main experiments are averaged across five seeds on CIFAR-100 (from-scratch ViT), CUB-200, FGVC-Aircraft, and Stanford Cars (pretrained ViT-Tiny), plus three-seed ViT-Base (patch size 16, $224\times224$ input) checks on FGVC-Aircraft; exact seed lists are in Appendix~\ref{sec:avg}. Notably, DFM is not augmentation-free; it operates in representation space alongside standard input augmentations that produce the paired strong- and weak-view inputs ($x^s$ and $x^w$).

\textbf{Baselines, variants, and evaluation protocol.}
\looseness=-1 We train a baseline with the identical architecture and training budget without the flow mechanism, and compare against a standard EMA teacher--student baseline (\textit{Teacher--Student}, pairing weak/strong views with an EMA teacher without the flow vector field or residual gate), label smoothing (LS), AugMix, combined Mixup-CutMix (\textbf{MC}, applying both Mixup and CutMix rather than evaluating them separately), and joint \textbf{DFM-MC} (combining DFM with Mixup-CutMix), alongside ablations removing the gate, source conditioning, flow loss, or endpoint loss, and a direct teacher-matching MSE variant. We report top-1 and top-5 accuracy, post-temperature negative log-likelihood (NLL), and unscaled 15-bin expected calibration error (ECE). With pretrained ViT-Tiny, DFM beats the baseline on CIFAR-100 (79.48 vs.\ 78.03) and Tiny-ImageNet (63.50 vs.\ 63.04) top-1 (Appendix~\ref{app:transfer_corr}).

\textbf{Compression and un-reindexed mixed-database retrieval protocol.}
\looseness=-1 To test whether DFM preserves feature-space compatibility after model compression, we evaluate zero-shot structured MLP channel pruning ($0\%$--$40\%$, coupled fc1--fc2 $\ell_1$ criterion) and five-seed post-recovery mixed-database vector retrieval across four compression settings: 4-bit weights with 8-bit activations (\texttt{W4A8}), 4-bit weights with 4-bit activations (\texttt{W4A4}), and $15\%$ or $30\%$ structured MLP pruning, followed by 3 epochs of recovery fine-tuning. Because re-computing and re-indexing (``backfilling'') all stored embeddings after compressing an encoder is costly, we build a 50/50 mixed database (averaged over complementary class-parity splits) in which half of the gallery keeps its original full-precision (dense) embeddings and the other half is encoded by the compressed model. Compressed-model queries are matched by cosine similarity against the combined database, and we report un-reindexed dense-database Top-1 accuracy, mean-centered cosine similarity (dense global mean removed), and cross-model bias rate (the share of dense-indexed class queries misrouted into compressed gallery entries). In our mixed-database retrieval and CIFAR-100 pruning evaluations, DFM uses the one-step refined representation $\hat{z}$ (and its corresponding classifier logits).

\section{Results}
\label{sec:results}

\subsection{Accuracies, ablations, and scaling}

\begin{table}[!t]
\begin{minipage}[t]{0.47\textwidth}
\centering
\scriptsize
\renewcommand{\arraystretch}{0.72}
\caption{CIFAR-100 five-seed results (300 epochs, mean $\pm$ std): clean top-1 and zero-shot 20\% MLP-pruned top-1 (\texttt{coupled\_l1}). \textit{Teacher--Student} is DFM without vector field and gate (EMA teacher--student pairing only).}
\label{tab:clean}
\setlength{\tabcolsep}{2.2pt}
\begin{tabular}{lcc}
\toprule
\textbf{Model} & \textbf{Clean} & \textbf{MLP-20\%}\\
\midrule
\multicolumn{3}{l}{\textit{Core comparison}}\\
Baseline & $68.47 \pm 0.55$ & $56.03 \pm 1.66$\\
\textbf{DFM} ($\lambda_{\mathrm{FM}}=0.25$) & $\mathbf{69.65 \pm 0.35}$ & $\mathbf{58.06 \pm 1.13}$\\
\midrule
\multicolumn{3}{l}{\textit{Standard regularizers}}\\
Label Smoothing & $68.66 \pm 0.51$ & $54.94 \pm 1.11$\\
AugMix & $61.80 \pm 0.15$ & $52.72 \pm 0.38$\\
\textbf{Mixup-CutMix} & $\mathbf{73.28 \pm 0.17}$ & $\mathbf{60.85 \pm 2.28}$\\
\midrule
\multicolumn{3}{l}{\textit{DFM variants and ablations}}\\
Teacher--Student (no field) & $68.44 \pm 0.48$ & $55.75 \pm 1.42$\\
Direct Teacher Match & $68.06 \pm 0.68$ & $52.94 \pm 0.99$\\
Ungated vector field & $69.25 \pm 0.47$ & $57.69 \pm 1.11$\\
No Source Cond. & $69.44 \pm 0.19$ & $\mathbf{58.53 \pm 0.80}$\\
No Transport ($\beta_{\mathrm{Trans}}=0$) & $68.53 \pm 0.15$ & $56.76 \pm 0.75$\\
Transport-Only ($\lambda_{\mathrm{FM}}=0$) & $69.50 \pm 0.66$ & $57.37 \pm 1.75$\\
\textbf{DFM-MC} ($\lambda_{\mathrm{FM}}=0.25$) & $\mathbf{71.86 \pm 0.46}$ & $55.26 \pm 3.36$\\
\bottomrule
\end{tabular}
\end{minipage}\hfill
\begin{minipage}[t]{0.50\textwidth}
\centering
\scriptsize
\renewcommand{\arraystretch}{0.76}
\caption{Pretrained ViT-Base (patch size 16, $224\times224$ input) on FGVC-Aircraft (three-seed mean $\pm$ std; post-temperature NLL).}
\label{tab:vitbase_main}
\setlength{\tabcolsep}{3pt}
\begin{tabular}{lccc}
\toprule
 & \textbf{Top-1 (\%)} & \textbf{Top-5 (\%)} & \textbf{NLL}\\
\midrule
Baseline & $82.81 \pm 0.30$ & $94.89 \pm 0.17$ & $0.658 \pm 0.007$\\
LS & $86.00 \pm 0.62$ & $95.59 \pm 0.16$ & $0.684 \pm 0.022$\\
MC & $\mathbf{87.77 \pm 0.20}$ & $\mathbf{96.81 \pm 0.22}$ & $\mathbf{0.500 \pm 0.011}$\\
DFM & $85.58 \pm 0.42$ & $95.59 \pm 0.14$ & $0.642 \pm 0.003$\\
\bottomrule
\end{tabular}
\vspace{3pt}

\captionof{table}{Single-run sensitivity of the flow-matching weight $\lambda_{\mathrm{FM}}$ on CIFAR-100 (top-1 \%; default $0.25$).}
\label{tab:lambda}
\setlength{\tabcolsep}{3.5pt}
\begin{tabular}{lcccccc}
\toprule
$\lambda_{\mathrm{FM}}$ & 0.00 & 0.10 & 0.20 & 0.25 & 0.30 & 0.50\\
\midrule
Top-1 & 69.48 & 68.87 & 69.53 & 69.38 & 69.20 & 68.72\\
\bottomrule
\end{tabular}
\end{minipage}
\end{table}

\looseness=-1 On CIFAR-100 trained from scratch, DFM improves top-1 accuracy over the matched baseline (Table~\ref{tab:clean}; $69.65\%$ vs.\ $68.47\%$, five-seed mean) and retains more accuracy under $20\%$ zero-shot MLP pruning ($58.06\%$ vs.\ $56.03\%$). Label smoothing matches the baseline within one standard deviation, AugMix lowers clean accuracy, and combined Mixup-CutMix (\textbf{MC}) reaches the highest standalone accuracy ($73.28\%$); joint training of DFM with MC (\textbf{DFM-MC}) falls between DFM and MC.

\looseness=-1 The ablations in Table~\ref{tab:clean} show where the gain comes from. An EMA teacher--student pair without any vector field (\textit{Teacher--Student}, $68.44\% \pm 0.48$) and direct MSE matching of student to teacher features without an auxiliary field (\textit{Direct Teacher Match}, $\frac{1}{d}\|z_s-\mathrm{sg}(z_t)\|_2^2$ with weight $0.25$, $68.06\% \pm 0.68$) stay around the baseline level ($68.47\% \pm 0.55$), so teacher guidance alone does not explain the improvement. Removing the endpoint loss (\textit{No Transport}, $68.53\% \pm 0.15$) also returns clean accuracy to the baseline. In contrast, removing the scalar gate (\textit{Ungated vector field}, $69.25\% \pm 0.47$) or the source conditioning (\textit{No Source Cond.}, $69.44\% \pm 0.19$) keeps most of the clean gain and gives similar accuracy under $20\%$ pruning ($57.69\% \pm 1.11$ and $58.53\% \pm 0.80$ vs.\ $58.06\% \pm 1.13$ for DFM), within about one standard deviation. This indicates that DFM does not depend on the algebraic input shortcut introduced by concatenating $z_s$ (whether the unconditioned variant preserves DFM's fine-grained calibration and mixed-database retrieval gains remains untested). On clean accuracy, setting $\lambda_{\mathrm{FM}}=0$ (\textit{Transport-Only}, $69.50\% \pm 0.66$) stays within one standard deviation of full DFM ($69.65\% \pm 0.35$), while the single-run sweep in Table~\ref{tab:lambda} varies between $68.72\%$ and $69.53\%$ across $\lambda_{\mathrm{FM}}\in[0,0.5]$ without a consistent trend; under $20\%$ MLP pruning, however, including the flow-matching term improves mean accuracy by $0.69$ points over \textit{Transport-Only} ($58.06\% \pm 1.13$ vs.\ $57.37\% \pm 1.75$) and reduces seed-to-seed variance (though still within one standard deviation). Consistently, skipping one-step refinement at test time changes accuracy by under $0.1$ points ($69.31\%$ vs.\ $69.38\%$) and integrating up to ten Euler steps changes accuracy by at most $0.02$ points, so the gain lies primarily in the trained backbone.

\looseness=-1 Scaling to pretrained ViT-Base on FGVC-Aircraft (Table~\ref{tab:vitbase_main}), DFM improves top-1 accuracy over the baseline by $2.77$ points ($85.58\%$ vs.\ $82.81\%$) and slightly lowers NLL ($0.642$ vs.\ $0.658$), but label smoothing ($86.00\%$) and Mixup-CutMix ($87.77\%$) reach higher top-1 accuracy, and MC also attains the lowest NLL ($0.500$); DFM's Top-5 matches label smoothing and trails MC.

\subsection{Four-dataset comparison, likelihood, and calibration}
\label{sec:multi_ds}
\looseness=-1 Table~\ref{tab:nll} compares single models on CIFAR-100 (from scratch) and three pretrained fine-grained benchmarks. DFM improves Top-1 and Top-5 accuracy over the baseline on CIFAR-100, CUB-200, and FGVC-Aircraft, whereas MC and LS lead standalone Top-1 accuracy overall and Stanford Cars favors input- and label-space regularizers. After temperature scaling, DFM improves NLL over both the baseline and LS on three of the four datasets; MC attains the lowest NLL on three datasets and DFM on CUB-200. Without temperature scaling, DFM reduces ECE relative to the baseline on all four datasets and attains the lowest ECE of all methods on every pretrained fine-grained benchmark.

\begin{table}[!htb]
\centering
\scriptsize
\caption{Single models on four datasets (five-seed mean $\pm$ std). For accuracy higher is better, for NLL and ECE lower is better. CIFAR-100 uses from-scratch ViT; CUB-200, FGVC-Aircraft, and Stanford Cars use pretrained ViT-Tiny.}
\label{tab:nll}
\setlength{\tabcolsep}{3.5pt}
\renewcommand{\arraystretch}{0.65}
\begin{tabular}{lcccc}
\toprule
 & \textbf{Base} & \textbf{LS} & \textbf{MC} & \textbf{DFM}\\
\midrule
\multicolumn{5}{l}{\textit{Top-1 accuracy (\%)}}\\
CIFAR-100 & $68.47 \pm 0.55$ & $68.66 \pm 0.51$ & $\mathbf{73.28 \pm 0.17}$ & $69.65 \pm 0.35$\\
CUB-200 & $75.48 \pm 0.54$ & $\mathbf{77.50 \pm 0.77}$ & $76.16 \pm 0.44$ & $76.32 \pm 0.38$\\
FGVC-Aircraft & $79.75 \pm 0.69$ & $\mathbf{82.83 \pm 0.73}$ & $82.26 \pm 0.30$ & $80.70 \pm 0.57$\\
Stanford Cars & $83.20 \pm 0.37$ & $86.80 \pm 0.39$ & $\mathbf{87.16 \pm 0.49}$ & $82.03 \pm 0.58$\\
\midrule
\multicolumn{5}{l}{\textit{Top-5 accuracy (\%)}}\\
CIFAR-100 & $89.89 \pm 0.30$ & $88.55 \pm 0.31$ & $\mathbf{92.71 \pm 0.17}$ & $90.63 \pm 0.23$\\
CUB-200 & $91.90 \pm 0.32$ & $92.53 \pm 0.36$ & $92.84 \pm 0.14$ & $\mathbf{93.29 \pm 0.22}$\\
FGVC-Aircraft & $93.87 \pm 0.29$ & $94.53 \pm 0.29$ & $\mathbf{95.13 \pm 0.20}$ & $94.63 \pm 0.25$\\
Stanford Cars & $95.63 \pm 0.20$ & $96.42 \pm 0.12$ & $\mathbf{97.12 \pm 0.27}$ & $95.34 \pm 0.15$\\
\midrule
\multicolumn{5}{l}{\textit{NLL}}\\
CIFAR-100 & $1.150 \pm 0.018$ & $1.286 \pm 0.025$ & $\mathbf{0.974 \pm 0.006}$ & $1.107 \pm 0.012$\\
CUB-200 & $1.011 \pm 0.025$ & $0.982 \pm 0.037$ & $0.965 \pm 0.024$ & $\mathbf{0.922 \pm 0.012}$\\
FGVC-Aircraft & $0.772 \pm 0.015$ & $0.727 \pm 0.025$ & $\mathbf{0.696 \pm 0.016}$ & $0.719 \pm 0.021$\\
Stanford Cars & $0.666 \pm 0.017$ & $0.590 \pm 0.018$ & $\mathbf{0.516 \pm 0.023}$ & $0.698 \pm 0.017$\\
\midrule
\multicolumn{5}{l}{\textit{ECE}}\\
CIFAR-100 & $14.92 \pm 0.35$ & $\mathbf{7.41 \pm 0.33}$ & $8.24 \pm 0.25$ & $13.68 \pm 0.24$\\
CUB-200 & $11.66 \pm 0.43$ & $26.96 \pm 0.42$ & $14.86 \pm 0.58$ & $\mathbf{7.44 \pm 0.33}$\\
FGVC-Aircraft & $10.86 \pm 0.62$ & $19.01 \pm 0.28$ & $8.40 \pm 0.58$ & $\mathbf{7.83 \pm 0.40}$\\
Stanford Cars & $7.27 \pm 0.32$ & $27.70 \pm 0.44$ & $17.55 \pm 0.53$ & $\mathbf{4.08 \pm 0.47}$\\
\bottomrule
\end{tabular}
\end{table}

\subsection{Backward-compatible retrieval after quantization and pruning}
\label{sec:mixed_db}
\begin{figure}[!tb]
\centering
\includegraphics[width=\linewidth]{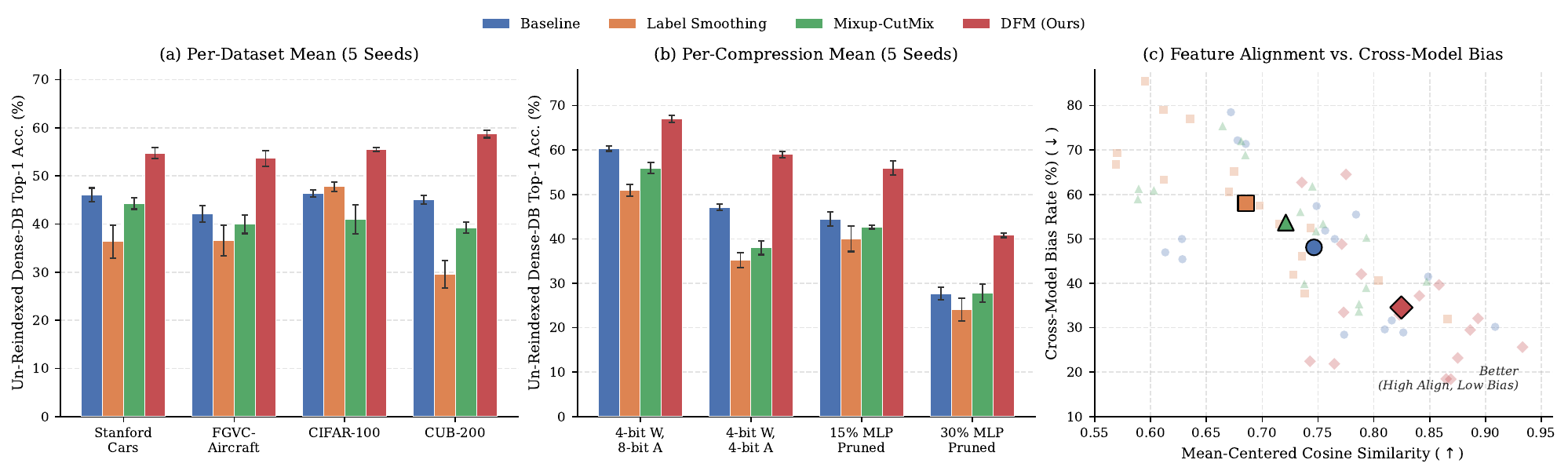}
\caption{Five-seed retrieval with a compressed query model against a 50/50 database of original (dense) and compressed gallery embeddings, after recovery fine-tuning. (a, b) Mean $\pm$ std un-reindexed dense-database Top-1 accuracy (higher is better) per dataset and per compression regime; 4-bit weights with 8-bit or 4-bit activations and $15\%$ or $30\%$ structured MLP pruning. (c) Mean-centered cosine similarity (higher is better) versus cross-model bias rate (lower is better) for all 16 five-seed cell means (faint markers) and overall method means (outlined markers). Exact values are in Table~\ref{tab:mixed_db_app}.}
\label{fig:mixed_fleet_cossim}
\end{figure}

\looseness=-1 A practical concern is whether a compressed encoder can still query a vector database whose entries were computed by the original encoder and are not re-indexed. Following the protocol in Section~\ref{sec:setup}, we compress each trained model by 4-bit quantization or structured MLP pruning, recover it with brief fine-tuning, and retrieve against a 50/50 database of original and compressed embeddings across all five seeds. Across all 16 dataset--regime settings (and in 80 of 80 seed-level evaluations), DFM attains both the highest mean-centered cosine similarity to the original embeddings and the highest un-reindexed Top-1 accuracy in every single cell, verified in the per-seed evaluation logs (Figure~\ref{fig:mixed_fleet_cossim}; marginal means in Table~\ref{tab:mixed_db_app}).

\looseness=-1 Averaged across all 16 settings and five seeds, DFM reaches $55.67 \pm 0.70\%$ un-reindexed Top-1 accuracy, compared with $44.90 \pm 0.75\%$ for the baseline, $41.11 \pm 0.84\%$ for Mixup-CutMix, and $37.57 \pm 1.90\%$ for label smoothing; the margin over the baseline is positive in every compression regime (DFM vs.\ baseline, in \%: $67.00$ vs.\ $60.35$ for \texttt{W4A8}, $58.98$ vs.\ $47.11$ for \texttt{W4A4}, $55.93$ vs.\ $44.46$ at $15\%$ pruning, $40.78$ vs.\ $27.68$ at $30\%$ pruning; Table~\ref{tab:mixed_db_app}). Although label smoothing and Mixup-CutMix lead standard (uncompressed) Top-1 classification accuracy (Table~\ref{tab:nll}), their representations drift during recovery fine-tuning and fall below the plain baseline on un-reindexed retrieval. DFM keeps higher mean-centered cosine similarity to the original embeddings ($0.82$ vs.\ $0.69$--$0.75$) and a lower cross-model bias rate ($34.54 \pm 0.80\%$ vs.\ $48.08\%$--$58.03\%$).

\subsection{Zero-shot structured MLP pruning}
\label{sec:mlp_pruning}
\looseness=-1 To evaluate structural robustness under width reduction without post-pruning fine-tuning, we prune $0\%$ to $40\%$ of MLP hidden channels using the coupled fc1--fc2 $\ell_1$ criterion (\texttt{coupled\_l1}), zeroing the lowest-scoring hidden channels in both layers. This contracts MLP hidden width directly and reduces MLP parameters and FLOPs without sparse kernels.

\begin{figure}[!tb]
\centering
\includegraphics[width=\linewidth]{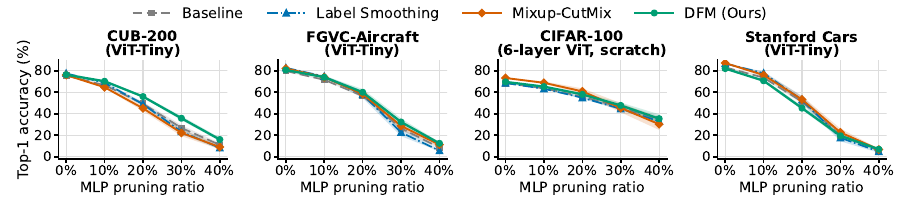}
\caption{Five-seed top-1 accuracy (mean $\pm$ std shaded bands) across zero-shot structured MLP channel pruning ratios ($0\%$--$40\%$, \texttt{coupled\_l1}) on CIFAR-100 (custom 6-layer ViT, $d=192$, patch size 4) and CUB-200, FGVC-Aircraft, and Stanford Cars (pretrained \texttt{ViT-Tiny}, $224\times224$). Numerical values are in Table~\ref{tab:pruning_app} (Appendix~\ref{app:pruning_detail}).}
\label{fig:mlp_pruning_5seeds}
\end{figure}

\looseness=-1 Across five seeds (Figure~\ref{fig:mlp_pruning_5seeds}; values in Table~\ref{tab:pruning_app}, Appendix~\ref{app:pruning_detail}), DFM degrades more gently than Mixup-CutMix, label smoothing, and the baseline on CUB-200, FGVC-Aircraft, and CIFAR-100. On CUB-200 and FGVC-Aircraft it loses fewer points as pruning grows and overtakes all competing methods at moderate-to-high ratios, even where it starts lower at $0\%$ (about $6.6$ points ahead at $20\%$ pruning on CUB-200). On CIFAR-100 it retains the highest fraction of dense accuracy and overtakes Mixup-CutMix at $30\%$--$40\%$ pruning. On Stanford Cars, DFM is below the baseline at $10\%$--$20\%$ pruning and Mixup-CutMix retains more accuracy through $30\%$ pruning; all methods lose accuracy steeply at $30\%$--$40\%$ without fine-tuning.

\subsection{Pairwise probability averaging and representation geometry}
\label{sec:pair_main}

\looseness=-1 Out-of-fold 5-fold cross-fitted probability averaging (per-member temperature scaling and blend-weight search at step $0.01$ on evaluation predictions; Appendix~\ref{sec:avg}) of two separately trained regularizers improves over the stronger member for nearly every pair (Table~\ref{tab:pair_app}, Appendix~\ref{app:pair}): accuracy gains range from $-0.06$ to $+3.19$ points (only Base-LS on FGVC-Aircraft is negative), and NLL falls in every case. Base-DFM leads mean rank in accuracy gain ($2.25$), followed by \textbf{DFM-MC} ($2.50$), which leads NLL change ($2.75$).

\looseness=-1 Because DFM regularizes in feature space while MC acts in input and label space, joint training (\textbf{Joint DFM-MC}) produces dataset-dependent top-1 outcomes: it improves over standalone DFM on CIFAR-100 (without surpassing standalone MC), stays roughly flat on CUB-200, and drops sharply on Stanford Cars (Table~\ref{tab:joint_vs_avg}). Training DFM and MC separately and averaging their post-training probabilities avoids joint-objective interference and outperforms every single-model and joint option across all three benchmarks.

\begin{table}[!htb]
\centering
\scriptsize
\renewcommand{\arraystretch}{0.85}
\caption{Five-seed Top-1 accuracy (\%): DFM, combined Mixup-CutMix (MC), joint training (\textbf{Joint}, DFM-MC), and post-training probability averaging (\textbf{Post-Train}, DFM-MC).}
\label{tab:joint_vs_avg}
\setlength{\tabcolsep}{4pt}
\begin{tabular}{lcccc}
\toprule
\textbf{Dataset} & \textbf{DFM} & \textbf{MC} & \textbf{Joint} & \textbf{Post-Train}\\
\midrule
CIFAR-100 & 69.65 & 73.28 & 71.86 & \textbf{74.94}\\
CUB-200 & 76.32 & 76.16 & 76.14 & \textbf{79.51}\\
Stanford Cars & 82.03 & 87.16 & 78.74 & \textbf{88.11}\\
\bottomrule
\end{tabular}
\end{table}

\looseness=-1 In latent space, one-step refinement shifts CIFAR-100 predictions only slightly ($69.31\%$ vs.\ $69.38\%$ in our representative run; t-SNE, centroid-distance, and silhouette analyses are in Appendix~\ref{app:geom_detail}). Mean gate values are $0.22$ (unchanged-correct), $0.30$ (unchanged-wrong), $0.37$ (broken by refinement), and $0.41$ (corrected), and the Jacobian spectral norm $s(z)=\|I+J_F(z)\|_2$ of the one-step update averages $1.48$ over 256 test images (Appendix~\ref{app:gate_sens}).

\section{Discussion, Limitations, and Conclusion}

\textbf{Discussion.}
\looseness=-1 Overall, the results support DFM as a practical training-time feature-space regularizer. It improves over the matched baseline in accuracy and likelihood on most benchmarks (except Stanford Cars, where it trails on Top-1, Top-5, and NLL), with the EMA teacher training-only, most standard-classification gains retained in the unrefined backbone, and optional one-step refinement available at inference (retained in our CIFAR-100 pruning and mixed-database retrieval evaluations); on pretrained fine-grained benchmarks it yields the lowest unscaled ECE, whereas MC and LS lead standalone top-1 accuracy. Under compression, DFM gives the strongest un-reindexed mixed-database retrieval across all 16 post-recovery settings and degrades more gently than MC, LS, and the baseline under zero-shot MLP pruning on three of four five-seed benchmarks. Post-training probability averaging of separately trained models improves over individual regularizers while avoiding the degradation seen under joint training.

\textbf{Limitations.}
\looseness=-1 Because the objective supervises the product of the scalar gate and vector field, the two components are not separately identifiable; because the field is conditioned on the source representation $z_s$, the paired target displacement is algebraically recoverable from the inputs rather than learned as an unrecoverable transport map. On CIFAR-100, \textit{Transport-Only} ($\lambda_{\mathrm{FM}}=0$) performs within one standard deviation of full DFM, so the teacher pairing and endpoint term drive much of the standalone gain (Table~\ref{tab:clean}).

\textbf{Conclusion.}
\looseness=-1 We formulated and studied DFM, a teacher-guided feature-space regularizer coupling student and EMA-teacher representations via a conditional vector field, scalar gate, and endpoint loss. DFM provides a practical training-time regularizer, improving over the baseline across multiple settings, preserving cross-model feature alignment for zero-backfill vector retrieval after compression, and pairing effectively with Mixup-CutMix via post-training probability averaging.

\clearpage
\bibliography{reference}

\appendix

\section{Additional Results}
\label{app:extra}

\subsection{Pretrained transfer and corruption robustness}
\label{app:transfer_corr}
Starting from ImageNet-1K pretrained ViT-Tiny weights (Table~\ref{tab:pretrained}), DFM improves both Top-1 and Top-5 accuracy over the pretrained baseline on CIFAR-100 and Tiny-ImageNet, while PT Mixup-CutMix achieves the highest CIFAR-100 Top-1 accuracy. Under 75 corruption conditions on from-scratch CIFAR-100-C (Table~\ref{tab:robustness_c}), DFM yields consistent Top-1 and Top-5 gains over the baseline, whereas input-space augmentations remain stronger under severe corruptions (Mixup-CutMix in Top-1 and AugMix in Top-5).

\begin{table}[!htb]
\begin{minipage}[t]{0.48\textwidth}
\centering
\scriptsize
\renewcommand{\arraystretch}{0.8}
\caption{Pretrained ViT-Tiny transfer on CIFAR-100 and Tiny-ImageNet.}
\label{tab:pretrained}
\begin{tabular}{lcc}
\toprule
\textbf{Model} & \textbf{Top-1 (\%)} & \textbf{Top-5 (\%)}\\
\midrule
\textit{CIFAR-100} & & \\
PT baseline & 78.03 & 95.08 \\
PT Mixup-CutMix & \textbf{81.68} & 95.71 \\
PT DFM & 79.48 & 95.95 \\
PT DFM-MC & 78.61 & \textbf{95.96}  \\
\midrule
\textit{Tiny-ImageNet} & & \\
PT baseline & 63.04 & 84.98 \\
\textbf{PT DFM} & \textbf{63.50} & \textbf{85.99} \\
\bottomrule
\end{tabular}
\end{minipage}\hfill
\begin{minipage}[t]{0.48\textwidth}
\centering
\scriptsize
\renewcommand{\arraystretch}{0.8}
\caption{Mean accuracy (\%) on CIFAR-100-C (from scratch, 5 seeds) across 15 corruptions $\times$ 5 severities (75 conditions).}
\label{tab:robustness_c}
\setlength{\tabcolsep}{3pt}
\begin{tabular}{lcc}
\toprule
\textbf{Model} & \textbf{Top-1} & \textbf{Top-5}\\
\midrule
Baseline & $25.34 \pm 0.38$ & $44.92 \pm 0.46$\\
AugMix & $26.42 \pm 0.29$ & $\mathbf{48.32 \pm 0.41}$\\
Mixup-CutMix & $\mathbf{27.62 \pm 0.30}$ & $47.71 \pm 0.39$\\
DFM & $25.93 \pm 0.31$ & $45.59 \pm 0.40$\\
DFM-MC & $26.90 \pm 0.15$ & $47.14 \pm 0.14$\\
\bottomrule
\end{tabular}
\end{minipage}
\end{table}

\subsection{Pairwise probability averaging}
\label{app:pair}

\begin{table}[!htb]
\centering
\small
\renewcommand{\arraystretch}{1.0}
\caption{Pairwise probability-averaging change relative to the stronger individual member across four datasets (five-seed mean). For accuracy gain (percentage points), positive is better; for NLL change, negative is better. Mean rank averages each pair's per-dataset rank ($1$ to $6$, average rank on ties) across the four datasets ($1$ is best).}
\label{tab:pair_app}
\setlength{\tabcolsep}{4pt}
\begin{tabular}{lccccc}
\toprule
 & \textbf{CIFAR-100} & \textbf{CUB-200} & \textbf{Aircraft} & \textbf{Cars} & \textbf{Mean rank}\\
\midrule
\multicolumn{6}{l}{\textit{Accuracy gain over stronger member (percentage points; higher is better)}}\\
Base-LS & 2.88 & 0.53 & -0.06 & 0.13 & 4.75\\
Base-MC & 1.52 & 2.58 & 1.07 & 0.86 & 3.75\\
LS-MC & 1.47 & 1.95 & 1.50 & 1.75 & 3.25\\
\textbf{Base-DFM} & 2.61 & 2.03 & 1.30 & 2.01 & \textbf{2.25}\\
\textbf{DFM-LS} & 2.57 & 1.54 & 0.49 & 0.51 & 4.50\\
\textbf{DFM-MC} & 1.67 & 3.19 & 1.45 & 0.95 & 2.50\\
\midrule
\multicolumn{6}{l}{\textit{NLL change relative to stronger member (lower is better)}}\\
Base-LS & -0.067 & -0.061 & -0.024 & -0.027 & 4.25\\
Base-MC & -0.047 & -0.094 & -0.048 & -0.018 & 4.63\\
LS-MC & -0.024 & -0.108 & -0.067 & -0.039 & 3.13\\
\textbf{Base-DFM} & -0.085 & -0.057 & -0.048 & -0.075 & 3.13\\
\textbf{DFM-LS} & -0.055 & -0.076 & -0.067 & -0.050 & 3.13\\
\textbf{DFM-MC} & -0.063 & -0.099 & -0.072 & -0.021 & \textbf{2.75}\\
\bottomrule
\end{tabular}
\end{table}

\subsection{Training-time details: refinement steps, clipping, and flow weight}
\label{app:clip}
Applying the learned field for 1, 2, 3, 5, or 10 Euler steps gives $69.38\%$, $69.37\%$, $69.39\%$, $69.36\%$, and $69.36\%$ on CIFAR-100, so extra steps provide no meaningful gain. In the representative run, unrefined features reach $69.31\%$ and one-step refinement reaches $69.38\%$. Table~\ref{tab:lambda} (main text) shows single-run sensitivity across $\lambda_{\mathrm{FM}}$ on CIFAR-100 ($\beta_{\mathrm{Trans}}=0.25$, distinct from the five-seed \textit{Transport-Only} and \textbf{DFM} summaries in Table~\ref{tab:clean}). The flow target is clipped to a maximum norm of $5$, which affected $94.29\%$ of samples in one reported run. In a separate single-run diagnostic sweep at a smaller flow weight ($\lambda_{\mathrm{FM}}=0.1$, distinct from the run in Table~\ref{tab:lambda}), clipping thresholds $3$, $5$, $7$, and $10$ gave $68.87\%$, $68.75\%$, $69.42\%$, and $69.50\%$; this illustrates sensitivity only and does not isolate the effect of clipping.

\subsection{Dataset- and regime-level breakdown for mixed-database retrieval}
\label{app:mixed_db_detail}
Table~\ref{tab:mixed_db_app} reports the exact five-seed per-dataset and per-regime post-recovery metrics plotted in Figure~\ref{fig:mixed_fleet_cossim} (averaged across seeds 42, 123, 777, 2024, and 2026).

\begin{table}[!htb]
\centering
\scriptsize
\renewcommand{\arraystretch}{0.88}
\setlength{\tabcolsep}{3pt}
\caption{Five-seed post-recovery mixed-database retrieval metrics across four datasets and four compression settings (16 configurations $\times$ 5 seeds = 80 evaluations). Un-reindexed Top-1 accuracy is reported as mean $\pm$ std across seeds; Mean-Centered CosSim and Cross-Model Bias are five-seed means. Best per row/metric in bold.}
\label{tab:mixed_db_app}
\begin{tabular}{lcccccccc}
\toprule
 & \multicolumn{4}{c}{\textbf{Un-Reindexed Top-1 Acc. (\%) [$\uparrow$]}} & \multicolumn{4}{c}{\textbf{Mean-Centered CosSim [$\uparrow$] / Cross-Model Bias (\%) [$\downarrow$]}}\\
\cmidrule(lr){2-5}\cmidrule(lr){6-9}
\textbf{Breakdown} & \textbf{Base} & \textbf{LS} & \textbf{MC} & \textbf{DFM} & \textbf{Base} & \textbf{LS} & \textbf{MC} & \textbf{DFM}\\
\midrule
\multicolumn{9}{l}{\textit{By dataset (mean across 4 compression settings)}}\\
Stanford Cars & $46.07 \pm 1.44$ & $36.35 \pm 3.44$ & $44.28 \pm 1.19$ & $\mathbf{54.74 \pm 1.19}$ & 0.72 / 49.95 & 0.64 / 62.08 & 0.70 / 53.29 & \textbf{0.78} / \textbf{36.41}\\
FGVC-Aircraft & $42.14 \pm 1.73$ & $36.58 \pm 3.20$ & $39.97 \pm 1.93$ & $\mathbf{53.67 \pm 1.62}$ & 0.72 / 54.37 & 0.67 / 60.97 & 0.69 / 57.01 & \textbf{0.82} / \textbf{39.57}\\
CIFAR-100 & $46.35 \pm 0.70$ & $47.80 \pm 0.98$ & $40.95 \pm 3.05$ & $\mathbf{55.54 \pm 0.42}$ & 0.83 / 38.89 & 0.79 / 40.71 & 0.78 / 48.08 & \textbf{0.89} / \textbf{31.70}\\
CUB-200 & $45.05 \pm 0.91$ & $29.57 \pm 2.88$ & $39.23 \pm 1.16$ & $\mathbf{58.74 \pm 0.80}$ & 0.72 / 49.12 & 0.64 / 68.34 & 0.71 / 56.31 & \textbf{0.81} / \textbf{30.48}\\
\midrule
\multicolumn{9}{l}{\textit{By compression regime (mean across 4 datasets)}}\\
4-bit Weights, 8-bit Act. & $60.35 \pm 0.58$ & $50.98 \pm 1.31$ & $55.94 \pm 1.23$ & $\mathbf{67.00 \pm 0.79}$ & 0.84 / 30.08 & 0.76 / 43.33 & 0.80 / 37.07 & \textbf{0.89} / \textbf{21.41}\\
4-bit Weights, 4-bit Act. & $47.11 \pm 0.73$ & $35.19 \pm 1.66$ & $38.02 \pm 1.59$ & $\mathbf{58.98 \pm 0.73}$ & 0.66 / 42.69 & 0.62 / 59.28 & 0.63 / 55.24 & \textbf{0.79} / \textbf{26.79}\\
15\% MLP Pruning & $44.46 \pm 1.53$ & $40.01 \pm 2.86$ & $42.68 \pm 0.42$ & $\mathbf{55.93 \pm 1.59}$ & 0.78 / 50.17 & 0.71 / 55.96 & 0.76 / 52.85 & \textbf{0.84} / \textbf{36.05}\\
30\% MLP Pruning & $27.68 \pm 1.43$ & $24.11 \pm 2.57$ & $27.78 \pm 1.96$ & $\mathbf{40.78 \pm 0.46}$ & 0.70 / 69.38 & 0.65 / 73.53 & 0.69 / 69.53 & \textbf{0.79} / \textbf{53.91}\\
\midrule
\textbf{Overall 16-Cell Mean} & $44.90 \pm 0.75$ & $37.57 \pm 1.90$ & $41.11 \pm 0.84$ & $\mathbf{55.67 \pm 0.70}$ & 0.75 / 48.08 & 0.69 / 58.03 & 0.72 / 53.67 & \textbf{0.82} / \textbf{34.54}\\
\bottomrule
\end{tabular}
\end{table}

\subsection{Noise calibration, occlusion, and centroid distance profiles}
\label{app:geom_detail}
\begin{figure}[H]
\centering
\begin{minipage}[t]{0.48\linewidth}
\centering
\includegraphics[height=110pt,keepaspectratio]{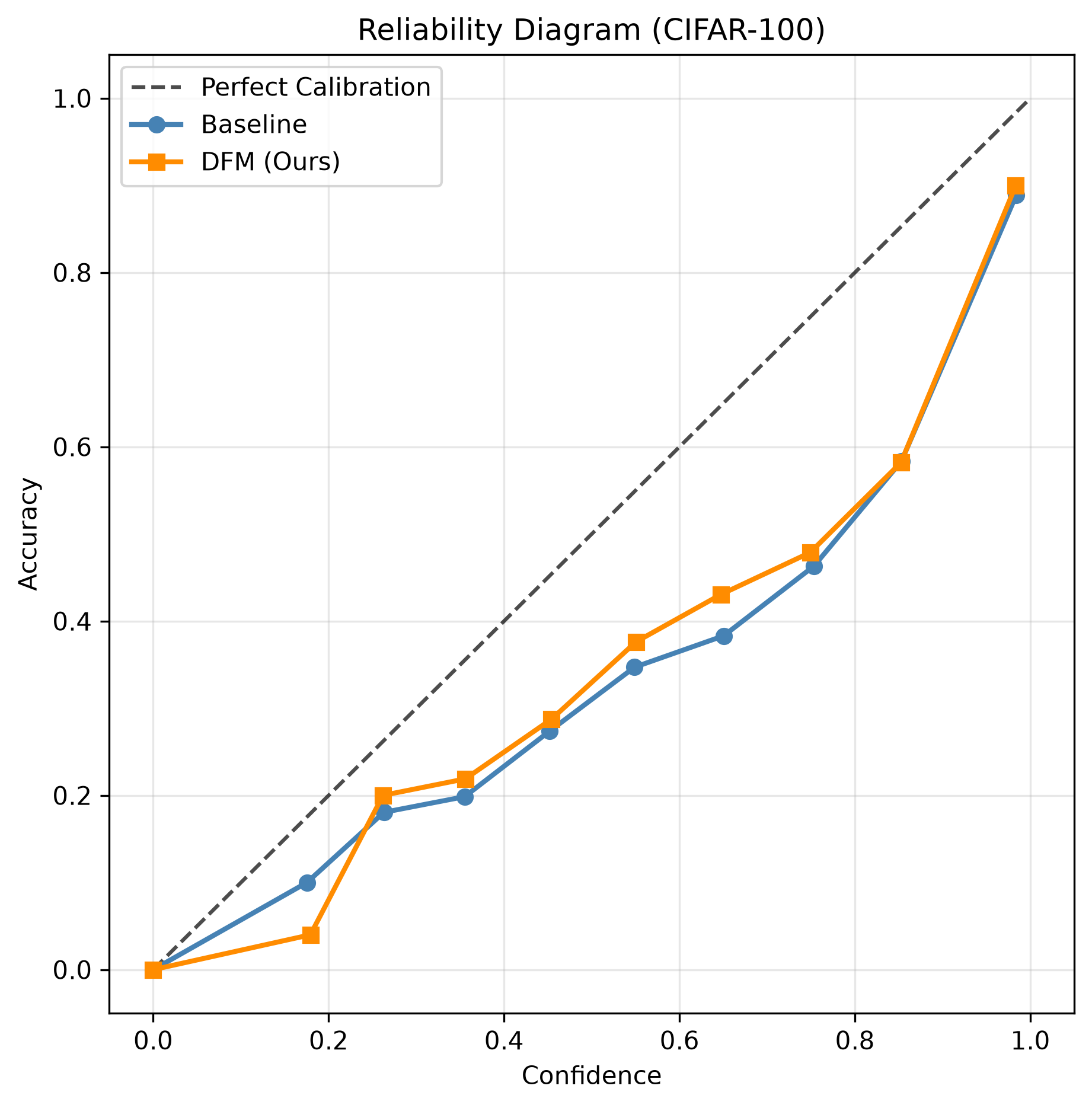}
\caption{Reliability diagram comparing baseline and DFM models on CIFAR-100.}
\label{fig:reliability_app}
\end{minipage}\hfill
\begin{minipage}[t]{0.48\linewidth}
\centering
\includegraphics[height=110pt,keepaspectratio]{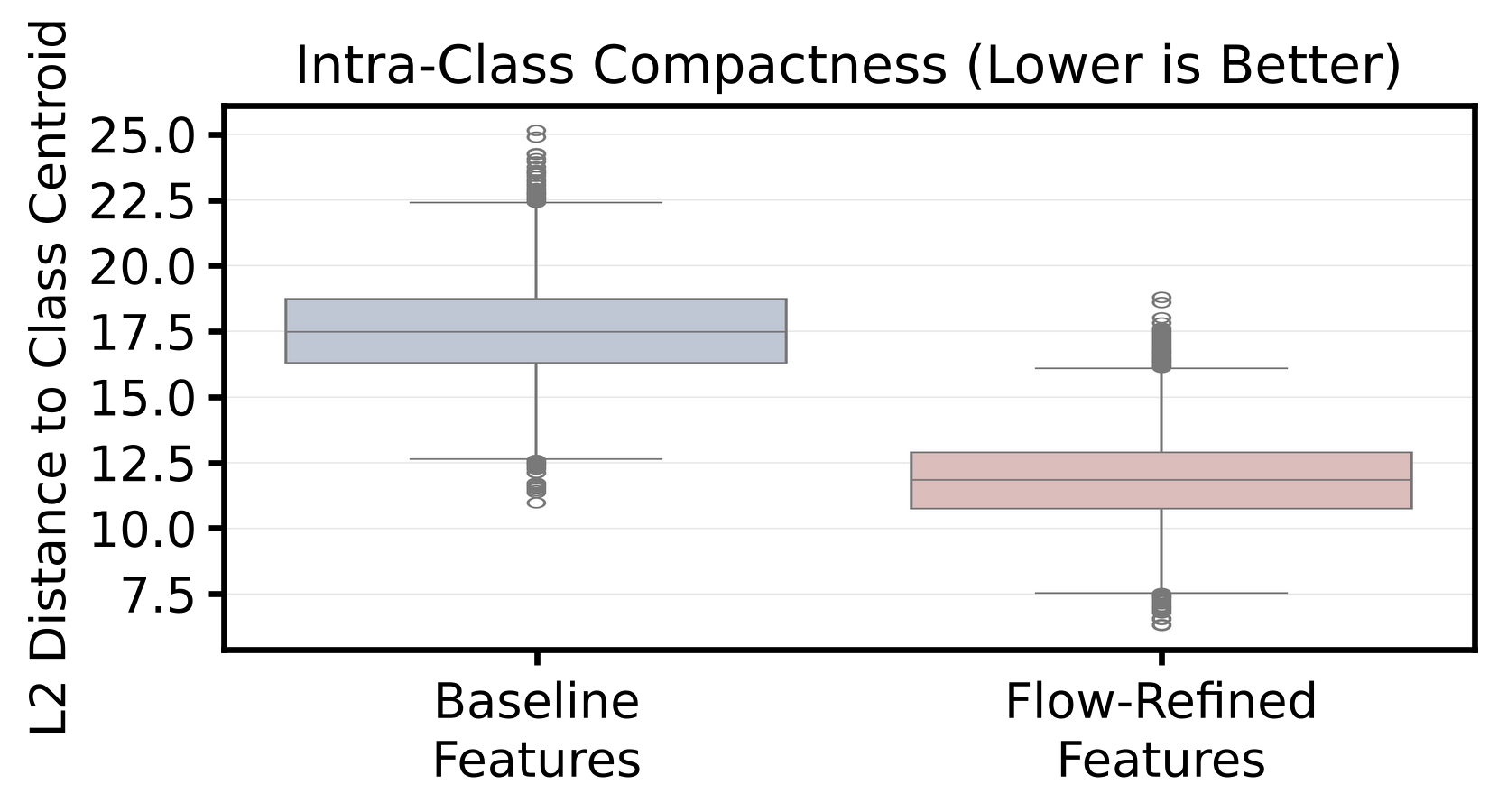}
\caption{All-test $L_2$ distances to each model's own training-set class centroids on CIFAR-100 (seed~42 EMA: baseline mean $17.67$, $\|z\|_2=20.78$; DFM $\hat{z}$ mean $11.93$, $\|z\|_2=14.95$). Most of the gap reflects norm scale; scale-invariant metrics are in the text.}
\label{fig:centroid_main}
\end{minipage}
\end{figure}

\begin{figure}[!htb]
\centering
\includegraphics[width=0.72\linewidth]{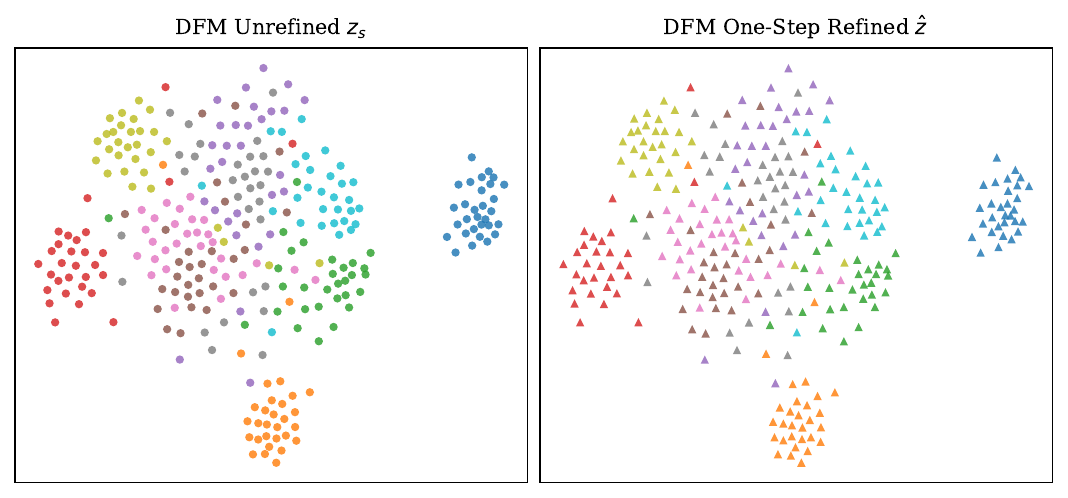}
\caption{Diagnostic jointly fitted t-SNE of 10 evenly spaced CIFAR-100 test classes (30 samples each, seed 42) from the DFM-trained model: unrefined backbone features $z_s$ (left) vs.\ one-step refined features $\hat{z}$ (right), plotted in shared coordinates. This figure checks that the one-step update induces only minor local shifts rather than measuring overall cluster quality (see Table~\ref{tab:robustness_app} for silhouette scores).}
\label{fig:geom_main}
\end{figure}

Table~\ref{tab:ece_noise_app} and Table~\ref{tab:robustness_app} report 15-bin ECE under Gaussian noise and severe-occlusion accuracy on CIFAR-100, Figure~\ref{fig:reliability_app} shows the uncorrupted CIFAR-100 reliability diagram, and Figure~\ref{fig:geom_main} provides a qualitative joint t-SNE diagnostic comparing DFM's unrefined ($z_s$) and one-step refined ($\hat{z}$) features in shared coordinates. Across all $10{,}000$ CIFAR-100 test samples (seed~42 EMA checkpoints), raw $L_2$ distance to each model's own training-set class centroids is lower for DFM $\hat{z}$ than for the baseline (mean $11.93$ vs.\ $17.67$, median $11.88$ vs.\ $17.62$; Figure~\ref{fig:centroid_main}), and DFM $z_s$ sits at $11.96$. However, most of the raw-$L_2$ gap reflects smaller feature norm on DFM (mean $\|z\|_2 = 14.95$ vs.\ $20.78$ for the baseline); after removing scale, DFM retains a modest advantage in normalized centroid distance ($L_2/\|z\|_2$: $0.798$ vs.\ $0.850$), cosine similarity to own unit-norm training centroids ($0.5852$ for $\hat{z}$ and $0.5758$ for $z_s$ vs.\ $0.5146$ for baseline), and test-set raw-$L_2$ silhouette score ($0.0244$ vs.\ $0.0192$; Table~\ref{tab:robustness_app}; cosine silhouette $0.0332$ vs.\ $0.0303$). Within DFM, the $126$ test samples corrected by one-step refinement move slightly closer to their own centroids ($12.55 \to 12.46$ raw $L_2$; cosine $0.4707 \to 0.4915$), whereas the $113$ broken samples move slightly farther ($12.41 \to 12.49$). (Table~\ref{tab:robustness_app} comes from a separate single-run evaluation log; re-evaluating the seed-42 EMA checkpoint gives $68.00\%$ and $69.44\%$ uncorrupted top-1 for baseline and DFM $\hat{z}$.) Because the silhouette shift is small and raw $L_2$ depends on representation scale, these reflect modest dispersion differences rather than conclusively tighter local clusters.

\begin{table}[!htb]
\centering
\begin{minipage}[t]{0.55\linewidth}
\vspace{0pt}
\centering
\footnotesize
\caption{15-bin ECE (\%) on uncorrupted CIFAR-100 and Gaussian-noise severities S1--S5.}
\label{tab:ece_noise_app}
\setlength{\tabcolsep}{3pt}
\begin{tabular}{lcccccc}
\toprule
\textbf{Evaluation} & \textbf{Uncorr.} & \textbf{S1} & \textbf{S2} & \textbf{S3} & \textbf{S4} & \textbf{S5}\\
\midrule
Baseline & 15.23 & 39.60 & 42.10 & 40.49 & \textbf{36.57} & \textbf{34.86}\\
DFM & \textbf{13.75} & \textbf{36.89} & \textbf{38.36} & \textbf{38.27} & 38.95 & 41.42\\
\bottomrule
\end{tabular}
\end{minipage}\hfill
\begin{minipage}[t]{0.42\linewidth}
\vspace{0pt}
\centering
\footnotesize
\caption{Uncorrupted and severe-occlusion accuracy (\%) and silhouette score on CIFAR-100 (single run).}
\label{tab:robustness_app}
\setlength{\tabcolsep}{2.5pt}
\begin{tabular}{lccc}
\toprule
\textbf{Model} & \textbf{Uncorr.} & \textbf{Occl.} & \textbf{Silh.}\\
\midrule
Baseline & 68.17 & 50.19 & 0.0192\\
Mixup-CutMix & \textbf{73.50} & \textbf{54.97} & 0.0416\\
DFM & 69.38 & 51.12 & 0.0244\\
DFM-MC & 73.29 & 54.44 & \textbf{0.0420}\\
\bottomrule
\end{tabular}
\end{minipage}
\end{table}

\subsection{Numerical values for zero-shot structured MLP pruning}
\label{app:pruning_detail}
Table~\ref{tab:pruning_app} lists the five-seed mean top-1 accuracy behind Figure~\ref{fig:mlp_pruning_5seeds}, together with the fraction of dense accuracy retained at $20\%$ and $40\%$ pruning (accuracy at that ratio divided by accuracy at $0\%$).

\begin{table}[H]
\centering
\scriptsize
\renewcommand{\arraystretch}{0.9}
\setlength{\tabcolsep}{4pt}
\caption{Five-seed mean top-1 accuracy (\%) under zero-shot coupled $\ell_1$ MLP-channel pruning (Figure~\ref{fig:mlp_pruning_5seeds}), and percentage of dense (0\%) accuracy retained at $20\%$ and $40\%$ pruning. Best per dataset and column in bold.}
\label{tab:pruning_app}
\begin{tabular}{llccccccc}
\toprule
\textbf{Dataset} & \textbf{Method} & \textbf{0\%} & \textbf{10\%} & \textbf{20\%} & \textbf{30\%} & \textbf{40\%} & \textbf{Ret.\ 20\%} & \textbf{Ret.\ 40\%}\\
\midrule
\multirow{4}{*}{CUB-200}
 & Baseline & 75.46 & 66.65 & 49.37 & 26.88 & 11.10 & 65.4 & 14.7 \\
 & Label Smoothing & \textbf{77.49} & 68.83 & 48.92 & 23.36 & 8.33 & 63.1 & 10.8 \\
 & Mixup-CutMix & 75.99 & 64.64 & 45.11 & 22.29 & 9.06 & 59.4 & 11.9 \\
 & DFM & 76.32 & \textbf{70.24} & \textbf{55.99} & \textbf{35.86} & \textbf{16.09} & \textbf{73.4} & \textbf{21.1} \\
\midrule
\multirow{4}{*}{FGVC-Aircraft}
 & Baseline & 79.74 & 71.56 & 56.60 & 26.55 & 8.56 & 71.0 & 10.7 \\
 & Label Smoothing & \textbf{82.67} & \textbf{74.67} & 57.89 & 22.68 & 5.71 & 70.0 & 6.9 \\
 & Mixup-CutMix & 82.12 & 74.01 & 58.36 & 28.70 & 11.30 & 71.1 & 13.8 \\
 & DFM & 80.70 & 74.01 & \textbf{60.03} & \textbf{32.36} & \textbf{12.52} & \textbf{74.4} & \textbf{15.5} \\
\midrule
\multirow{4}{*}{CIFAR-100}
 & Baseline & 68.47 & 63.69 & 56.03 & 45.98 & 34.67 & 81.8 & 50.6 \\
 & Label Smoothing & 68.66 & 63.23 & 54.94 & 44.63 & 33.01 & 80.0 & 48.1 \\
 & Mixup-CutMix & \textbf{73.28} & \textbf{68.81} & \textbf{60.85} & 45.44 & 30.32 & 83.0 & 41.4 \\
 & DFM & 69.65 & 65.28 & 58.06 & \textbf{47.79} & \textbf{35.45} & \textbf{83.4} & \textbf{50.9} \\
\midrule
\multirow{4}{*}{Stanford Cars}
 & Baseline & 83.18 & 73.62 & 51.31 & 20.11 & 5.78 & \textbf{61.7} & 6.9 \\
 & Label Smoothing & 86.72 & \textbf{77.74} & 53.00 & 17.68 & 4.90 & 61.1 & 5.6 \\
 & Mixup-CutMix & \textbf{87.14} & 76.03 & \textbf{53.29} & \textbf{22.75} & 6.75 & 61.2 & 7.7 \\
 & DFM & 82.04 & 70.72 & 45.29 & 19.58 & \textbf{7.05} & 55.2 & \textbf{8.6} \\
\bottomrule
\end{tabular}
\end{table}

\subsection{Gate values and local sensitivity}
\label{app:gate_sens}
\begin{figure}[H]
\centering
\begin{minipage}[t]{0.48\linewidth}
\centering
\includegraphics[width=\linewidth]{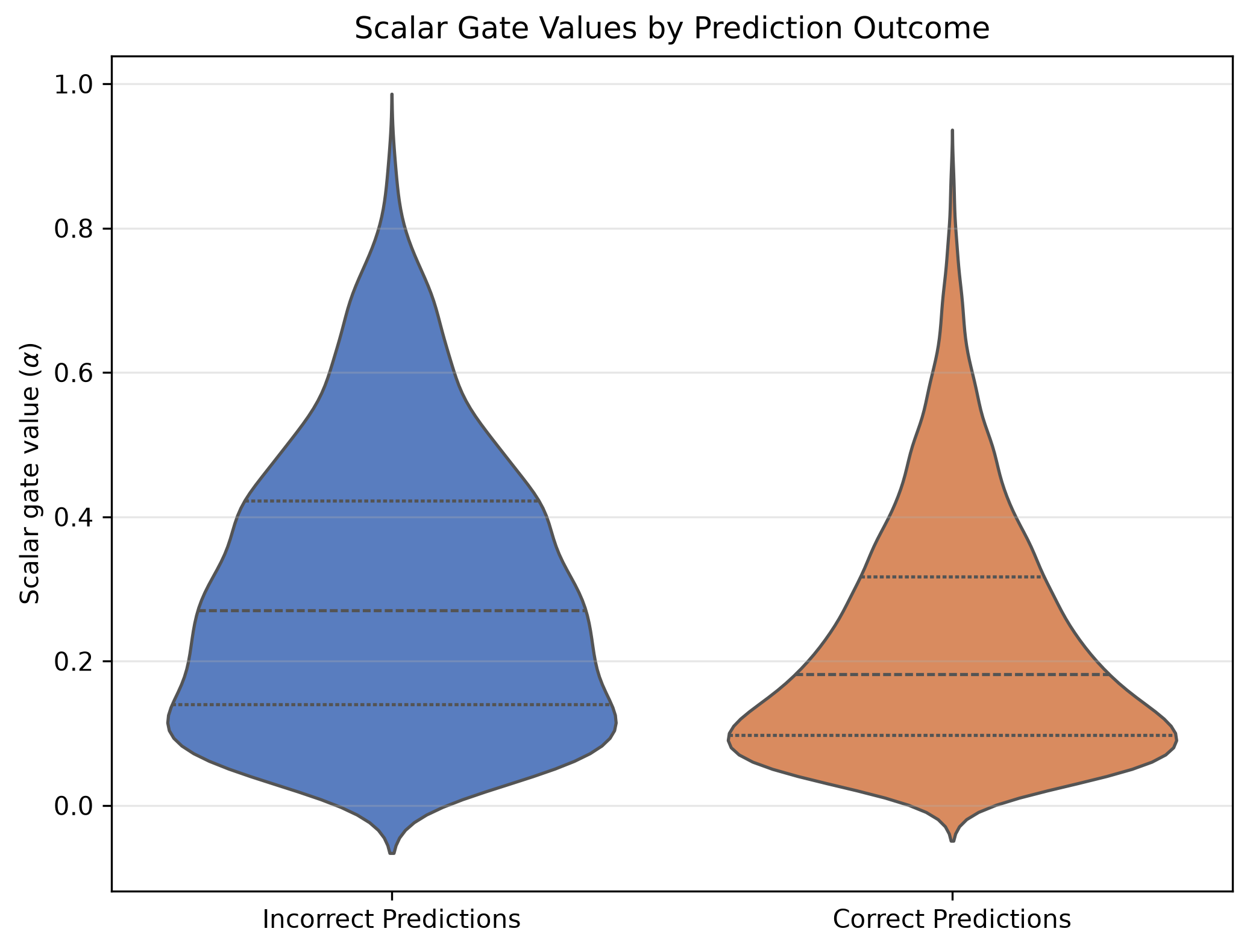}
\caption{Binary scalar gate $\alpha$ distributions on CIFAR-100 (incorrect vs.\ correct predictions; four-way outcome means are given in the text).}
\label{fig:alpha_app}
\end{minipage}\hfill
\begin{minipage}[t]{0.48\linewidth}
\centering
\includegraphics[width=\linewidth]{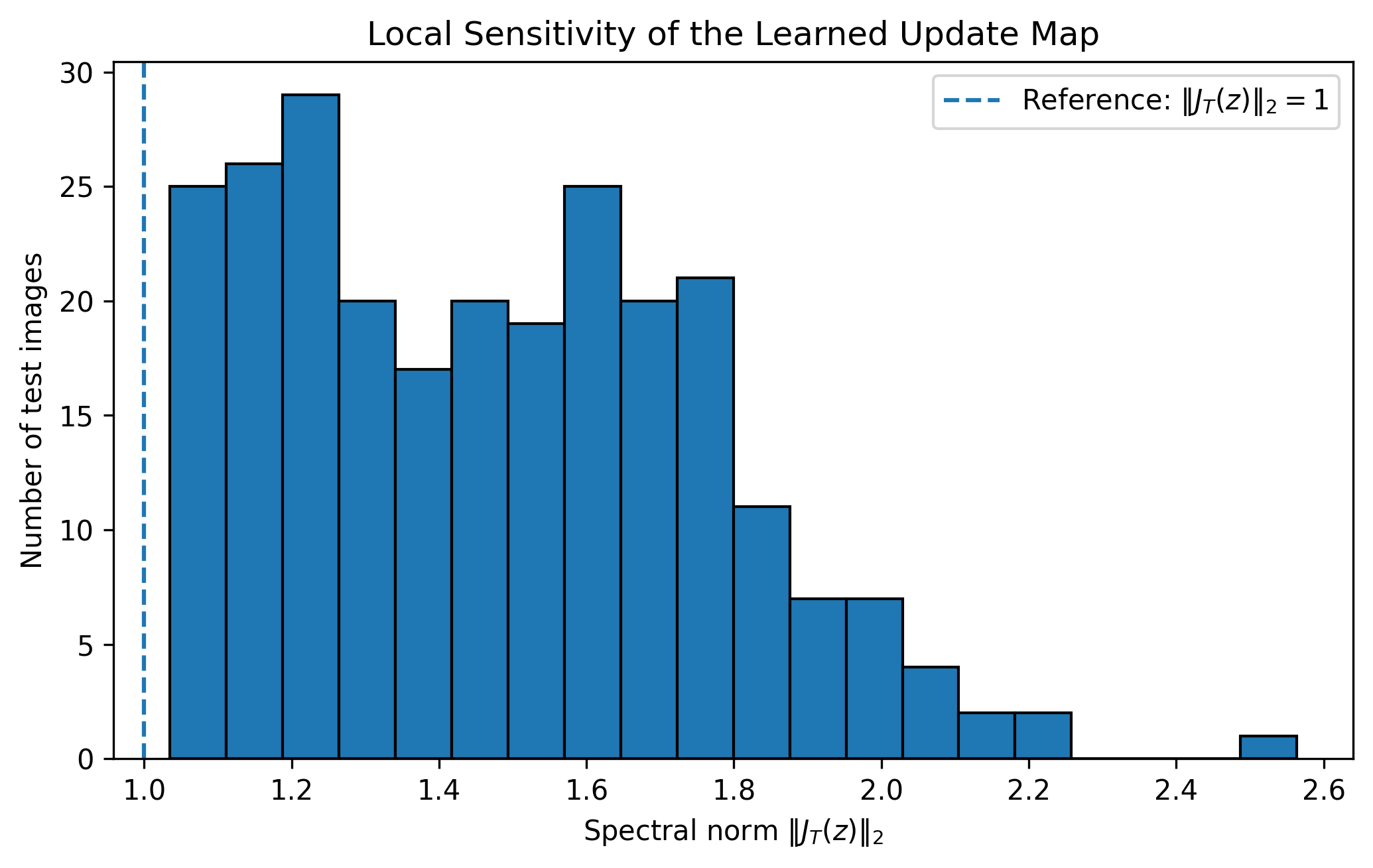}
\caption{Spectral norm of the one-step update Jacobian over 256 test samples; reference value one.}
\label{fig:field_sensitivity_app}
\end{minipage}
\end{figure}

Figure~\ref{fig:alpha_app} shows gate distributions across prediction outcomes. On CIFAR-100 the mean gate value is $0.22$ for images correct before and after refinement, $0.30$ for images wrong before and after, $0.37$ for images the refinement breaks, and $0.41$ for images it corrects. For the pretrained Tiny-ImageNet model the corresponding values are $0.48$ and $0.69$ for images unchanged-correct and corrected. Because only the product of gate and field is supervised, these are statistics of sample-dependent scaling and not a mistake detector.

We also study the local sensitivity of the one-step update map
\begin{equation}
    T(z)=z+F(z),\qquad F(z)=\alpha_{\phi}(z)\,v_{\psi}(z+e(0),z),
\end{equation}
where $e(0)$ is the learned time embedding at the initial time. Its Jacobian is $J_T(z)=I+J_F(z)$, including the dependence of both the gate and the field inputs on $z$, with spectral norm $s(z)=\|J_T(z)\|_2$. On 256 evenly sampled CIFAR-100 test images (Figure~\ref{fig:field_sensitivity_app}), $s(z)$ has mean $1.48$ (std $0.29$), median $1.45$, and range $1.03$ to $2.56$, exceeding one on all 256 images.

\section{Additional Implementation Details}
\label{app:impl}

The student and teacher networks use identical architectures. During training, the student receives the heavily augmented strong view, while the EMA teacher receives the weak view. The strong view uses random crops, horizontal flips, CIFAR AutoAugment, normalization, and random erasing ($p=0.25$); the weak view uses only random crops, horizontal flips, and normalization. Standard CIFAR-100 normalization statistics are applied: $(0.5071,0.4867,0.4408)$ for the mean and $(0.2675,0.2565,0.2761)$ for the standard deviation. Combined \textbf{Mixup-CutMix} (\textbf{MC}) applies Mixup and CutMix input/label mixing rather than evaluating them as separate standalone baselines, and is paired with DFM both jointly (\textbf{DFM-MC}) and via post-training probability averaging. For a larger pretrained backbone on FGVC-Aircraft, we use an ImageNet-pretrained ViT-Base model with $16\times16$ patches and $224\times224$ resolution.

The vector-field network processes a concatenation of the interpolated representation with an added learned time embedding ($z(\tau) + e(\tau)$) and the original student representation $z_s$ (in the \textit{No Source Cond.} ablation, the $z_s$ slot is zero-masked so parameter count stays unchanged while removing the source-conditioning signal). It comprises a linear layer ($2d \rightarrow 2d$), LayerNorm, ReLU, dropout ($p=0.1$), and a final linear layer ($2d \rightarrow d$). The scalar gate uses linear layers ($d \rightarrow d/4 \rightarrow 1$) with ReLU and sigmoid activations.

\section{Hyperparameters}
\label{sec:avg}
\begin{itemize}[leftmargin=*]
    \item Seeds: five-seed experiments (classification, pruning, probability averaging, and mixed-database retrieval) use seeds 42, 123, 777, 2024, and 2026; three-seed ViT-Base experiments use seeds 42, 123, and 777.
    \item Datasets: CIFAR-100, Tiny-ImageNet, CUB-200, FGVC-Aircraft, and Stanford Cars with standard public train/test splits.
    \item Backbones: a custom 6-layer ViT (embedding dimension 192, 6 attention heads, patch size 4; MLP ratio 2.0 from scratch on CIFAR-100 and 4.0 when pretrained on Tiny-ImageNet), pretrained \texttt{ViT-Tiny} (\texttt{vit\_tiny\_patch16\_224}) on the three fine-grained benchmarks (CUB-200, FGVC-Aircraft, and Stanford Cars), pretrained \texttt{ViT-Base} (patch size 16, $224\times224$ input) on FGVC-Aircraft.
    \item Epochs and batch size: 300 epochs with batch size 512 for from-scratch CIFAR-100; 100 epochs with batch size 256 for pretrained Tiny-ImageNet; 100 epochs with batch size 64 for fine-grained FGVC runs.
    \item Optimizer: AdamW with initial learning rate $5\times10^{-4}$ from scratch, $5\times10^{-5}$ for pretrained CIFAR/Tiny-ImageNet, and $1\times10^{-4}$ for fine-grained FGVC runs, weight decay $10^{-4}$, gradient clipping at norm $1.0$, and EMA decay $0.999$ (or $0.995$ for fine-grained runs).
    \item Flow weights and clipping: $\lambda_{\mathrm{FM}}=0.25$, $\beta_{\mathrm{Trans}}=0.25$, and target displacement clipping at norm $5.0$.
    \item Blending and corruption evaluation: out-of-fold 5-fold cross-fitted temperature scaling and blend-weight search (step $0.01$) on evaluation predictions; corruption accuracy averaged across 15 types $\times$ 5 severities (75 conditions).
    \item Post-recovery mixed-database retrieval: 3 epochs of recovery fine-tuning after structured MLP pruning (\texttt{lr}=$10^{-4}$) or 4-bit weight quantization (\texttt{lr}=$5\times10^{-5}$), evaluated over complementary 50/50 class-parity gallery splits of full-precision and compressed embeddings across all five seeds.
\end{itemize}

\end{document}